%% file: Team-BASH-Krueger-et-al_GermEval2026.tex
\documentclass[11pt]{article}

\usepackage[final]{acl}

\usepackage{times}
\usepackage{latexsym}
\usepackage[T1]{fontenc}
\usepackage[utf8]{inputenc}
\usepackage{microtype}
\usepackage{inconsolata}
\usepackage{graphicx}
\usepackage{amsmath}
\usepackage{tabularx}
\usepackage{xurl}

\usepackage[absolute,showboxes,overlay]{textpos}

\newcommand{\llammlein}{LL\"aMmlein-1B}
\def\qwen25{Qwen2.5-7B}

\title{BASH@GermEval Shared Task 2026: Transformer Ensembles for German Harmful Content Detection in Social Media}

\author{
  \textbf{Max Kr\"uger\textsuperscript{1}},
  \textbf{Patrick Gustav Blaneck\textsuperscript{4}},
  \textbf{Christian Rene Thelen\textsuperscript{1,3}}
\\
  \textbf{Niklas Grieger\textsuperscript{1,2,5}},
  \textbf{Stephan Bialonski\textsuperscript{1,2}}
\\
\\
  \textsuperscript{1}Department of Medical Engineering and Technomathematics
\\
  \textsuperscript{2}Institute for Data-Driven Technologies
\\
  FH Aachen University of Applied Sciences, J\"ulich, Germany
\\
\\
  \textsuperscript{3}Academic and Research Department Engineering Hydrology
\\
  \textsuperscript{4}IT Center
\\
  RWTH Aachen University, Aachen, Germany
\\
\\
  \textsuperscript{5}Department of Information and Computing Sciences
\\
  Utrecht University, Utrecht, The Netherlands
\\
  \small{\textbf{Correspondence:} \href{mailto:bialonski@fh-aachen.de}{bialonski@fh-aachen.de}}
}

\begin{document}
\maketitle

\begin{abstract}
Harmful content detection in social media is important for supporting moderation and the empirical analysis of online political communication.
In German social media, such detection remains challenging because calls to action (C2A), attacks on the liberal democratic basic order (DBO), violence-related content (VIO), and defamatory offenses (DEF) can be expressed indirectly and can be ambiguous.
We present team BASH's approaches to the GermEval 2026 Shared Task on Harmful Content Detection in Social Media, using fine-tuned ModernGBERT, \qwen25{}, GBERT-Large, and \llammlein{} models combined with ensembling methods and task-specific lexical features.
Across our submissions, our best macro-$F_1$ scores were 0.88 (C2A), 0.65 (DBO), 0.45 (VIO), and 0.79 (DEF).
These results suggest that fine-tuned ensembles of German-capable transformer models provide a practical strategy for harmful content detection in German social media.
\end{abstract}

\begingroup
\TPMargin{2mm}
\begin{textblock*}{20.4cm}[0.5,0](10.5cm,27.6cm)
  \centering
  \small
  This work has been peer-reviewed and accepted for publication in the KONVENS 2026 workshop proceedings. Please cite as: Krüger M, Blaneck PG, Thelen CR, Grieger N, and Bialonski S. 2026. BASH@GermEval Shared Task 2026: Transformer Ensembles for German Harmful Content Detection in Social Media. In Proceedings of the 22nd Conference on Natural Language Processing (KONVENS 2026): Workshops, Hamburg, Germany (forthcoming).
\end{textblock*}
\endgroup

\input{sections/introduction}

\input{sections/data-and-tasks}

\input{sections/methods}

\input{sections/results}

\input{sections/limitations}

\section*{Acknowledgements}

We are grateful to M. Rei\ss{}el and V. Sander for providing us with computing resources.

\end{document}

%% file: sections/introduction.tex
\section{Introduction}

User comments on social media can shape perceptions of public discourse and influence the trajectory of online debates \citep{Kubin2024}.
At the same time, social media platforms can contain harmful content relevant to political communication and moderation \citep{Zhuravskaya2020,Ramos2024}, including calls to action, attacks on the liberal democratic basic order, defamatory offenses, and violence-related statements \citep{Felser2025}.
Automated detection systems can support moderators and scientists in screening large collections of user-generated content.
However, harmful content detection remains challenging because malicious intent can be expressed indirectly, often depends on social and political context, and occurs in the informal language typical of social media.

The GermEval 2026 Shared Task on Harmful Content Detection in Social Media \citep{Felser2026} continues the GermEval 2025 harmful content shared task, which addressed calls to action (C2A), attacks on the liberal democratic basic order (DBO), and violence-related statements (VIO) in German social media posts \citep{Felser2025}.
The 2026 edition extends this setting by adding the detection of defamatory offenses (DEF) and reformulating the VIO subtask as a multi-class classification problem rather than a binary one.
Motivated by the strong performance of BERT-based systems and transformer ensembles in the previous shared task \citep{Wunderle2025,Kopcke2025}, our team BASH (Berts Against Social Harm) explores ensembles of ModernGBERT and GBERT models, complemented by additional \qwen25{} and \llammlein{} models.
We combine these models through soft voting and calibrated blending, and further investigate the integration of task-specific lexical features.
Our implementation is available online.\footnote{\href{https://github.com/dslaborg/BASH-GermEval-2026}{github.com/dslaborg/BASH-GermEval-2026}}

\section{Related Work}

Recent approaches to harmful content detection mostly rely on pretrained transformer language models \citep{Jahan2023,Ramos2024,Albladi2025}.
Encoder-only models such as BERT \citep{Devlin2018} and multilingual variants such as XLM-RoBERTa \citep{Conneau2020} have become common components of modern NLP systems, while German models such as GBERT and GELECTRA have shown strong performance on German-language tasks \citep{Chan2020}.
Prior GermEval systems have also demonstrated the value of ensembling transformer models for classification \citep{Risch2018,Risch2020,Bornheim2021} and the effectiveness of efficient fine-tuning strategies such as QLoRA for adapting large language models \citep{Bornheim2024}.
More recent German benchmarks \citep{Pfister2024} and GermEval 2025 systems \citep{Wunderle2025,Kopcke2025} further suggest that model choice remains important, with strong results reported for ModernGBERT \citep{Wunderle2026}, \llammlein{} \citep{Pfister2025}, and Qwen3 embedding models \citep{Thelen2025,Zhang2025}.
Transformer representations can also be complemented by task-specific lexical features, which are often integrated into the final classification layers of deep learning models \citep{Blaneck2022,Petersen2025}.
In contrast, traditional feature-based approaches and shallow models typically require extensive manual feature engineering and have achieved comparatively weaker results in previous competitions \citep{Gross2024,Felser2025}.

Unlike prior GermEval systems, which often relied on ensembles of transformer models from the same model family and combined predictions using soft voting, our approach compares and integrates models based on both encoder-only and decoder-only architectures.
We further explore a more complex aggregation scheme we refer to as calibrated blending with temperature scaling and optimized encoder-decoder ensemble weights.

%% file: sections/data-and-tasks.tex
\section{Data and Tasks}
\label{sec:data-and-tasks}

\definecolor{subC2A}{HTML}{0072B2}
\definecolor{subDBO}{HTML}{E69F00}
\definecolor{subVIO}{HTML}{D55E00}
\definecolor{subDEF}{HTML}{009E73}

The GermEval 2026 Shared Task on Harmful Content Detection in Social Media \citep{Felser2026} consisted of four subtasks: (i) the binary detection of calls to action (C2A), defined as orders or requests for a specific action or behavior, (ii) the classification of statements concerning the liberal democratic basic order (DBO) of the Federal Republic of Germany into \texttt{criticism}, \texttt{agitation}, \texttt{subversive}, and \texttt{nothing}, (iii) the detection of violence (VIO), with statements classified into \texttt{propensity}, \texttt{call2violence}, \texttt{support}, \texttt{glorification}, \texttt{other}, and \texttt{nothing}, and (iv) the binary detection of defamatory offenses (DEF) under Sections~185--187 StGB.

All four datasets consist of posts and comments associated with a right-wing extremist movement, collected between December 2014 and July 2016 \citep{Felser2025} (see Figure~\ref{fig:example-posts} for examples).
To anonymize the data, the organizers replaced mentions of press outlets, police authorities, groups, and individuals with the placeholders \texttt{[@PRE]}, \texttt{[@POL]}, \texttt{[@GRP]}, and \texttt{[@IND]}, respectively.

\setlength{\fboxsep}{5pt}
\newcommand{\expost}[6]{%
  \colorbox{#1!8}{\parbox{\dimexpr\columnwidth-2\fboxsep\relax}{%
    \textcolor{#1}{\textbf{#2}}\hfill\texttt{\small #3}\\[2pt]
    ``#5''\\
    \emph{``#6''}\\[-2pt]
    \mbox{}\hfill\textcolor{gray}{\tiny\texttt{#4}}}}\\[5pt]}

\begin{figure}[t]
\centering
\small
\expost{subC2A}{Call to Action (C2A)}{TRUE}{855034907868267}{Jetzt erst recht,auf zu PEGIDA am Montag in Dresden}{Now more than ever, off to PEGIDA on Monday in Dresden}
\expost{subDBO}{Liberal Democratic Basic Order (DBO)}{subversive}{1584}{An die Waffen rein im budes tag}{To arms, into the Bundestag}
\expost{subVIO}{Violence Detection (VIO)}{call2violence}{1107835912588164}{Knüppel raus und ab gehts!!}{Get the clubs out and off we go!!}
\expost{subDEF}{Defamatory Offences (DEF)}{TRUE}{882353881803036}{Dieses ganze verlogene Pack ist so wiederlich.}{This whole lying pack is so disgusting.}
\caption{Exemplary posts from the training sets of the four subtasks, quoted verbatim with English glosses. The top-right entry in each box denotes the ground-truth label. Dataset IDs are shown in grey at the bottom right.}
\label{fig:example-posts}
\end{figure}

\begin{figure}[t]
  \centering
  \includegraphics{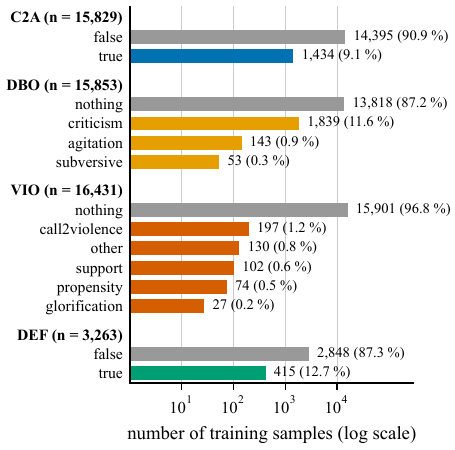}
  \caption{Class distributions of the training sets of the four GermEval 2026 subtasks (log scale). Majority classes are shown in gray.}
  \label{fig:train-class-distribution}
\end{figure}

Each dataset was split into a public training set and a blind test set used to evaluate the final Shared Task submissions.
The training sets contained 15,829 (C2A), 15,853 (DBO), 16,431 (VIO), and 3,263 (DEF) posts, while the corresponding test sets contained 2,982, 3,165, 4,108, and 577 posts, respectively.
The class distributions of the four datasets were heavily skewed towards the majority classes, which accounted for 87.2~\% (DBO: \texttt{nothing}) to 96.8~\% (VIO: \texttt{nothing}) of the samples (see Figure~\ref{fig:train-class-distribution}).
This imbalance was most severe for the multi-class DBO and VIO subtasks, where the minority classes comprised only 53 (0.33~\%; \texttt{subversive}) and 27 (0.16~\%; \texttt{glorification}) samples, respectively.

\paragraph{Overlap with GermEval 2025 VIO data.}

Since the GermEval 2026 Shared Task continues the GermEval 2025 Shared Task, we compared the datasets provided for both competitions to determine whether the 2025 data could be used as additional training data.
This comparison showed that the GermEval 2026 task reused the training data from the C2A and DBO subtasks.
For VIO, however, we found that the 2026 test set contained 1,465 samples (35.66~\% of all test samples) that were part of the 2025 training set.
Although the VIO subtask was expanded from a binary classification in 2025 to a six-class classification problem in 2026, this overlap nevertheless constitutes a data leak and could introduce a positive bias in systems developed for the GermEval 2026 version of the VIO subtask.
Consequently, we refrained from using any data or model checkpoints derived from the 2025 task for the VIO task.

%% file: sections/methods.tex
\section{Methods}
\label{sec:methods}

We prepared four submissions for the GermEval 2026 Shared Task, exploring different model configurations and ensembling strategies.
Tables~\ref{tab:model-configurations1} and~\ref{tab:model-configurations2} summarize the systems submitted for each subtask.
We describe the individual components in detail below.

\subsection{Preprocessing and Data Split}

We applied two preprocessing schemes prior to tokenization, which we refer to as \emph{light} and \emph{full} preprocessing.
Both schemes were designed to reduce the number of characters that may lead to unknown or unnecessarily fragmented tokens.
In the light scheme, we replaced \verb|`| (U+0060) and \verb|´| (U+00B4) with \verb|'| (U+0027), and \textellipsis{} (U+2026) with \verb|...| (U+002E U+002E U+002E).
The full scheme included all steps of the light scheme and additionally replaced \verb|û| (U+00FB) and \verb|ù| (U+00F9) with \verb|ü| (U+00FC), and \verb|õ| (U+00F5) with \verb|ö| (U+00F6).

For model development, we split the official training data provided by the Shared Task organizers into five stratified folds.
These folds were used for model selection, hyperparameter tuning, and ensemble optimization.
After determining the final model configurations, we recombined the folds and trained the submission models on the full training data.
For selected models, we additionally reserved 10\% of the available training data as an early stopping set to reduce overfitting and training time.

\subsection{Models and Training}

\begin{table*}[t]
    \small
    \centering
    \begin{tabularx}{\textwidth}{X|XXX|X}
        \textbf{setting}                   & \multicolumn{3}{c|}{\textbf{submission 1}}                                                                                                                   & \textbf{submission 2}                                                                                                                                                                                                                 \\
                                           & \textbf{C2A and DBO}                                                                                                                                         & \textbf{VIO}                             & \textbf{DEF}                                                                                                                                                 & \textbf{all subtasks}       \\
        \hline
        models                             & \texttt{ModernGBERT-134M} / \texttt{\qwen25{}}                                                                                                               & \texttt{\qwen25{}} with lexical features & \texttt{GBERT-Large} / \texttt{\qwen25{}}                                                                                                                    & \texttt{ModernGBERT-1B}     \\
        \hline
        model checkpoint                   & GermEval 2025\textsuperscript{1,2} / original\textsuperscript{3}                                                                                             & original\textsuperscript{3}              & original\textsuperscript{4} / original\textsuperscript{3}                                                                                                    & original\textsuperscript{5} \\
        \hline
        data preprocessing                 & light / full                                                                                                                                                 & full                                     & light / full                                                                                                                                                 & --                          \\
        \hline
        data split                         & 5-fold CV / 5-fold CV                                                                                                                                        & 5-fold CV                                & 5-fold CV / 5-fold CV                                                                                                                                        & all training data           \\
        \hline
        early stopping                     & yes / yes                                                                                                                                                    & yes                                      & yes / yes                                                                                                                                                    & no                          \\
        \hline
        maximum sequence length            & 128 / 256                                                                                                                                                    & 256                                      & 128 / 256                                                                                                                                                    & 256                         \\
        \hline
        fine-tuning type                   & full / QLoRA                                                                                                                                                 & QLoRA                                    & full / QLoRA                                                                                                                                                 & LoRA                        \\
        \hline
        LoRA rank $r$                      & -- / $r=16$                                                                                                                                                  & $r=16$                                   & -- / $r=16$                                                                                                                                                  & $r=8$                       \\
        \hline
        epochs                             & 10 / 5                                                                                                                                                       & 5                                        & 10 / 5                                                                                                                                                       & 5                           \\
        \hline
        batch size                         & 64 / 4                                                                                                                                                       & 8                                        & 64 / 4                                                                                                                                                       & 8                           \\
        \hline
        gradient accumulation              & -- / 4                                                                                                                                                       & 2                                        & -- / 4                                                                                                                                                       & 1                           \\
        \hline
        learning rate                      & $5 \times 10^{-5}$ / $2 \times 10^{-4}$                                                                                                                      & $2 \times 10^{-4}$                       & $5 \times 10^{-5}$ / $2 \times 10^{-4}$                                                                                                                      & $5 \times 10^{-5}$          \\
        \hline
        loss function                      & CE / focal ($\gamma=2$)                                                                                                                                      & focal ($\gamma=2$)                       & CE / focal ($\gamma=2$)                                                                                                                                      & CE                          \\
        \hline
        ensembling within model category   & avg. logits / --                                                                                                                                             & --                                       & avg. logits / --                                                                                                                                             & avg. probabilities          \\
        \hline
        ensembling across model categories & $\tau_{\mathrm{enc}} = \tau_{\mathrm{dec}} = 1$ (\ref{eq:head-temperature-scaling}), arithmetic mean, $\lambda$ optimized on CV (\ref{eq:arithmetic-fusion}) & --                                       & $\tau_{\mathrm{enc}} = \tau_{\mathrm{dec}} = 1$ (\ref{eq:head-temperature-scaling}), arithmetic mean, $\lambda$ optimized on CV (\ref{eq:arithmetic-fusion}) & --                          \\
    \end{tabularx}
    \par\smallskip
    {\footnotesize
        \textsuperscript{1}\href{https://huggingface.co/abullard1/germeval2025-c2a-moderngbert-cw_and_focal}{abullard1/germeval2025-c2a-moderngbert-cw\_and\_focal}, \textsuperscript{2}\href{https://huggingface.co/abullard1/germeval2025-dbo-moderngbert-cw_and_focal}{abullard1/germeval2025-dbo-moderngbert-cw\_and\_focal}, \textsuperscript{3}\href{https://huggingface.co/Qwen/Qwen2.5-7B-Instruct}{Qwen/Qwen2.5-7B-Instruct}, \textsuperscript{4}\href{https://huggingface.co/deepset/gbert-large}{deepset/gbert-large}, \textsuperscript{5}\href{https://huggingface.co/LSX-UniWue/ModernGBERT_1B}{LSX-UniWue/ModernGBERT\_1B}
    }
    \caption{
        Model and training configurations for submissions~1 and~2.
        For submission~1, the C2A and DBO systems used the same configuration.
        Entries separated by ``/'' follow the order of the backbones listed in the \emph{models} row.
        Models were first ensembled \emph{within a model category} by averaging output logits or probabilities and then \emph{across model categories} using calibrated blending (see Equation~\ref{eq:prediction-fusion}), with fixed hyperparameters given in the row \emph{ensembling across model categories} (affected formula numbers denoted in parentheses).
        Submission~2 consisted of the same \texttt{ModernGBERT-1B} configuration for all four subtasks.
        Abbreviations: CV denotes cross-validation, CE denotes cross-entropy, and avg. denotes averaged.
        ``--'' denotes \emph{not used} or \emph{not applicable}.
    }
    \label{tab:model-configurations1}
\end{table*}

We experimented with two categories of pretrained large language models.
The first category consisted of encoder-only models, namely \texttt{ModernGBERT-134M}, \texttt{ModernGBERT-1B}~\citep{Wunderle2026}, and \texttt{GBERT-Large}~\citep{Chan2020}.
The second category comprised decoder-only models, namely \texttt{\qwen25{}}~\citep{Yang2024} and \texttt{\llammlein{}}~\citep{Pfister2025}.

All models served as pretrained backbones and were extended with randomly initialized classification heads.
For encoder-only models, the embedding of the classification token was passed to a multi-layer perceptron (MLP), whose architecture varied by backbone.
The MLP used with the GBERT models consisted of a linear layer with hidden size 768, a Tanh activation, dropout with $p=0.1$, and a final linear layer whose number of output neurons depended on the subtask.
For ModernGBERT, the MLP consisted of a linear layer with hidden size 768, a GELU activation, layer normalization, and a final subtask-specific linear layer.
For the standard decoder-only models, we mapped the hidden representation of the final non-padding token to the subtask-specific classes with a linear classification head.
The pretrained backbones were initialized either from the original pretrained checkpoints or from checkpoints released by a participant of the GermEval 2025 Shared Task~\citep{Bullard2025}.
Due to the data overlap between the 2025 and 2026 VIO subtasks (see Section~\ref{sec:data-and-tasks}), we used the previous year's checkpoints only for the C2A and DBO subtasks.

Models were trained either by updating all model weights (\emph{full} fine-tuning) or by using low-rank adaptation (LoRA)~\citep{Hu2022} or its quantized variant, QLoRA~\citep{Dettmers2023}, following the winning approach of the GermEval 2025 Shared Task~\citep{Wunderle2025}.
Low-rank adapters were inserted into all attention modules with a scaling factor of $\alpha=32$ and dropout probability $p=0.1$.
To account for the class imbalance described in Section~\ref{sec:data-and-tasks}, we class-weighted the loss functions, with weights $w_c=N/(C \cdot n_c)$ for each class $c$, where $N$ denotes the size of the respective training split, $C$ the number of classes, and $n_c$ the number of instances belonging to class $c$.
We used the AdamW optimizer for full fine-tuning and its 8-bit variant for LoRA and QLoRA.
The remaining training hyperparameters are reported in Tables~\ref{tab:model-configurations1} and~\ref{tab:model-configurations2}.

For the violence detection subtask, which was most strongly affected by class imbalance, we additionally investigated the integration of lexical features.
These features comprised 512 term frequency-inverse document frequency (TF--IDF) features extracted from the training data and nine character-level features: text length in characters, text length in tokens, uppercase-token ratio, digit ratio, punctuation ratio, number of exclamation marks, number of question marks, presence of repeated punctuation strings, and presence of URLs.
We concatenated the resulting 521-dimensional feature vector with the embeddings of a \texttt{\qwen25{}} model.
The combined representation was then passed to an MLP consisting of a linear layer with hidden size 256, layer normalization, a ReLU activation, dropout with $p=0.1$, and a final linear projection to the six classes of the VIO subtask.

\subsection{Ensembling}

\begin{table*}[t]
    \small
    \centering
    \begin{tabularx}{\textwidth}{X|X|XXX}
        \textbf{setting}                   & \textbf{submission 3}                                     & \multicolumn{3}{c}{\textbf{submission 4}}                                                             \\
                                           & \textbf{all subtasks}                                     & \textbf{C2A and DBO}                      & \textbf{VIO}                & \textbf{DEF}                \\
        \hline
        models                             & \texttt{ModernGBERT-1B} / \texttt{\llammlein}             & \texttt{ModernGBERT-134M}                 & \texttt{ModernGBERT-1B}     & \texttt{GBERT-Large}        \\
        \hline
        model checkpoint                   & original\textsuperscript{1} / original\textsuperscript{2} & GermEval 2025\textsuperscript{3,4}        & original\textsuperscript{1} & original\textsuperscript{5} \\
        \hline
        data preprocessing                 & -- / --                                                   & full                                      & --                          & full                        \\
        \hline
        data split                         & full / full                                               & full                                      & full                        & full                        \\
        \hline
        early stopping                     & no / no                                                   & yes                                       & no                          & yes                         \\
        \hline
        maximum sequence length            & 256 / 256                                                 & 128                                       & 256                         & 128                         \\
        \hline
        fine-tuning type                   & LoRA / QLoRA                                              & full                                      & LoRA                        & full                        \\
        \hline
        LoRA rank $r$                      & $r=8$ / $r=8$                                             & --                                        & $r=8$                       & --                          \\
        \hline
        epochs                             & 5 / 5                                                     & 10                                        & 5                           & 10                          \\
        \hline
        batch size                         & 8 / 8                                                     & 64                                        & 8                           & 64                          \\
        \hline
        gradient accumulation              & 1 / --                                                    & --                                        & 1                           & --                          \\
        \hline
        learning rate                      & $5 \times 10^{-5}$ / $5 \times 10^{-5}$                   & $5 \times 10^{-5}$                        & $5 \times 10^{-5}$          & $5 \times 10^{-5}$          \\
        \hline
        loss function                      & CE / CE                                                   & CE                                        & CE                          & CE                          \\
        \hline
        ensembling within model category   & avg. probabilities / avg. probabilities                   & avg. logits                               & avg. probabilities          & avg. logits                 \\
        \hline
        ensembling across model categories & fully optimized on CV                                     & --                                        & --                          & --                          \\
    \end{tabularx}
    \par\smallskip
    {\footnotesize
        \textsuperscript{1}\href{https://huggingface.co/LSX-UniWue/ModernGBERT_1B}{LSX-UniWue/ModernGBERT\_1B}, \textsuperscript{2}\href{https://huggingface.co/LSX-UniWue/LLaMmlein_1B}{LSX-UniWue/LLaMmlein\_1B}, \textsuperscript{3}\href{https://huggingface.co/abullard1/germeval2025-c2a-moderngbert-cw}{abullard1/germeval2025-c2a-moderngbert-cw}, \textsuperscript{4}\href{https://huggingface.co/abullard1/germeval2025-dbo-moderngbert-cw}{abullard1/germeval2025-dbo-moderngbert-cw}, \textsuperscript{5}\href{https://huggingface.co/deepset/gbert-large}{deepset/gbert-large}
    }
    \caption{
        Model and training configurations for submissions~3 and~4.
        Entries separated by ``/'' follow the order of the backbones listed in the \emph{models} row.
        Abbreviations and notations follow those in Table~\ref{tab:model-configurations1}.
    }
    \label{tab:model-configurations2}
\end{table*}

To increase robustness, we trained multiple instances of each model with different random initializations of the classification head and, where applicable, different validation splits for early stopping.
The resulting checkpoints were combined in several ensembling strategies.
Within each model category, i.e., encoder-only or decoder-only models, we aggregated checkpoints by averaging their predicted class probabilities or logits (see Tables~\ref{tab:model-configurations1} and~\ref{tab:model-configurations2}).

For ensembles combining encoder-only and decoder-only models, we explored a more complex ensembling scheme, which we refer to as calibrated blending.
Model outputs (either logits or probabilities; see Tables~\ref{tab:model-configurations1} and~\ref{tab:model-configurations2}) were first averaged within each model category.
We then normalized the averaged values with a softmax operation, applied category-specific temperature scaling, and normalized the scaled outputs again using softmax.
Let $q_{h,k}(x_i)$ denote the logit or probability vector predicted for sample $x_i$ by the $k$-th model in category $h$, where $h \in \{\mathrm{enc},\mathrm{dec}\}$.
Furthermore, let $N_h$ be the number of models in category $h$ and $\tau_h$ the corresponding temperature parameter.
The averaged and temperature-scaled category probabilities $p_h(x_i)$ were computed as follows:

\begin{equation}
    \label{eq:head-temperature-scaling}
    \begin{aligned}
        \overline{p}_h(x_i)
         & =
        \mathrm{softmax}\!\left(
        \dfrac{1}{N_h}
        \sum_{k=1}^{N_h} q_{h,k}(x_i)
        \right),
        \\[1.5em]
        p_h(x_i)
         & =
        \mathrm{softmax}\!\left(
        \dfrac{\log \overline{p}_h(x_i)}{\tau_h}
        \right).
    \end{aligned}
\end{equation}

\begin{table*}[t]
    \centering
    \setlength{\tabcolsep}{4.5pt}
    \begin{tabular}{llllll}
        \hline
        \textbf{Sub.} & \textbf{Submission Description}                                     & \textbf{C2A}      & \textbf{DBO}      & \textbf{VIO}      & \textbf{DEF}      \\
        \hline
        1             & \texttt{ModernGBERT-134M} (5 runs) + \texttt{\qwen25{}}             & 0.85              & 0.52              & -                 & -                 \\
        1             & \texttt{\qwen25{}} with lexical features                            & -                 & -                 & 0.21              & -                 \\
        1             & \texttt{GBERT-Large} (10 runs) + \texttt{\qwen25{}}                 & -                 & -                 & -                 & 0.76              \\
        2             & \texttt{ModernGBERT-1B} (10 runs)                                   & \textbf{0.88}     & \textbf{0.65}     & \textbf{0.45} (4) & 0.75              \\
        3             & \texttt{ModernGBERT-1B} (25 runs) + \texttt{\llammlein{}} (25 runs) & \textbf{0.88} (2) & \textbf{0.65} (3) & \textbf{0.45}     & 0.76              \\
        4             & \texttt{ModernGBERT-134M} (50 runs)                                 & 0.84              & 0.58              & -                 & -                 \\
        4             & \texttt{ModernGBERT-1B} (25 runs)                                   & -                 & -                 & \textbf{0.45}     & -                 \\
        4             & \texttt{GBERT-Large} (50 runs)                                      & -                 & -                 & -                 & \textbf{0.79} (4) \\
        \hline
    \end{tabular}
    \caption{
        Official GermEval 2026 test set scores (macro-$F_1$) for the four submissions (Sub.) across the four subtasks.
        The best scores for each subtask are highlighted in bold, the placements of our best submissions on the official leaderboard are denoted in parentheses (out of 11 participants for the C2A subtask, 12 for the DBO and DEF subtasks, and 10 for the VIO subtask).
    }
    \label{tab:submission-results}
\end{table*}

The resulting encoder and decoder probabilities were then combined by calculating either a weighted arithmetic mean or a normalized weighted geometric mean.
For the arithmetic mean, we used

\begin{equation}
    \label{eq:arithmetic-fusion}
    f_{\mathrm{arith}}(p_{\mathrm{enc}},p_{\mathrm{dec}})
    =
    \lambda p_{\mathrm{enc}} + (1-\lambda)p_{\mathrm{dec}} .
\end{equation}

where $\lambda \in [0,1]$ controls the weight assigned to the encoder-only ensemble.
The geometric mean for class $c$ was calculated as

\begin{equation}
    \label{eq:geometric-fusion}
    \begin{aligned}
        z_c
         & =
        p_{\mathrm{enc},c}^{\lambda}
        p_{\mathrm{dec},c}^{1-\lambda},
        \\[1.0em]
        f_{\mathrm{geom}}(p_{\mathrm{enc}},p_{\mathrm{dec}})_c
         & =
        \dfrac{z_c}{\displaystyle\sum_j z_j}.
    \end{aligned}
\end{equation}

The final class probabilities for sample $x_i$ were then given by

\begin{equation}
    \label{eq:prediction-fusion}
    \begin{aligned}
        P(x_i)
         & =
        f\bigl(p_{\mathrm{enc}}(x_i), p_{\mathrm{dec}}(x_i)\bigr),
        \\[0.6em]
         & \quad
        f \in \{f_{\mathrm{arith}}, f_{\mathrm{geom}}\}.
    \end{aligned}
\end{equation}

The temperature parameters $\tau_{\mathrm{enc}}$ and $\tau_{\mathrm{dec}}$, the ensemble weight $\lambda$, and the choice between arithmetic and geometric mean were either fixed or optimized on the cross-validation folds.
We used the macro-$F_1$ score as the optimization objective, matching the official ranking metric of the Shared Task.

All experiments were conducted on a compute cluster equipped with four NVIDIA A100-SXM4 GPUs with 40~GB of VRAM each.
Fine-tuning a single \texttt{ModernGBERT-1B} model required approximately 1~h for the C2A, DBO, and VIO subtasks and 12~min for the DEF subtask.
Smaller models required less time, even when fully fine-tuned, with a single \texttt{ModernGBERT-134M} model taking around 30~min for the C2A, DBO, and VIO subtasks and 7~min for the DEF subtask.

%% file: sections/results.tex
\section{Results}
\label{sec:results}

Table~\ref{tab:submission-results} reports the official evaluation scores (macro-$F_1$) on the test set for our team's submissions.
The first submission was our exploratory submission before retraining the models on the full training datasets.
It comprised an ensemble combining five encoder-only \texttt{ModernGBERT-134M} models and a single decoder-only \texttt{\qwen25{}} model for the C2A and DBO subtasks.
For VIO, we submitted a \texttt{\qwen25{}} model with additional lexical features.
Our DEF submission consisted of ten encoder-only \texttt{GBERT-Large} models and a single \texttt{\qwen25{}} model.

In the second submission, we trained ten \texttt{ModernGBERT-1B} models for each subtask on the full training datasets.
Compared to the first submission, macro-$F_1$ scores improved slightly for C2A from 0.85 to 0.88 and remained relatively stable for DEF (0.76 and 0.75).
For DBO and VIO, we observed more substantial increases in model performance, with macro-$F_1$ scores improving from 0.52 to 0.65 and from 0.21 to 0.45, respectively.
We hypothesize that the performance improvements observed for the C2A, DBO, and VIO subtasks are due to the ensembles containing a larger number of model runs, as well as the larger training dataset.
The ensemble used for DEF in the first submission already contained a large number of models and even two different model types, which might explain the relatively stable performance despite the increase in training data size.

The third submission extended the second by increasing the ensemble size to 25 encoder-only \texttt{ModernGBERT-1B} models and 25 decoder-only \texttt{\llammlein{}} models.
Despite the increased ensemble size and diversity, we observed no notable increase or decline in macro-$F_1$ scores across all four subtasks.
We hypothesize that the added models created insufficiently complementary predictions from which ensembling could profit, indicating a saturation of the submitted setup.

The fourth submission further examined the effect of ensemble size and composition.
For the VIO task, increasing the \texttt{ModernGBERT-1B} ensemble from 10 to 25 models did not change the macro-$F_1$ score.
Removing the 25 \texttt{\llammlein} models used in the third submission likewise left the score unchanged at 0.45.
For the DEF task, increasing the \texttt{GBERT-Large} ensemble from 10 to 50 models while removing the \texttt{\qwen25} model improved the macro-$F_1$ score from 0.76 to 0.79.
For C2A and DBO, replacing the \texttt{ModernGBERT-134M} and \texttt{\qwen25} models of the first submission with an ensemble of 50 \texttt{ModernGBERT-134M} models yielded mixed results.
The C2A score decreased from 0.85 to 0.84, whereas the DBO score increased from 0.52 to 0.58.
Since ensemble composition and size varied simultaneously between some submissions, their individual effects cannot be disentangled.
Nevertheless, the unchanged VIO score across the second, third, and fourth submissions suggests
limited additional benefit from increasing ensemble size or model diversity for that subtask.

\section{Conclusion}

In conclusion, fine-tuned ensembles of German-capable transformer models produced our strongest submitted results, achieving rank 2 on the official GermEval 2026 Shared Task leaderboard for the C2A subtask, rank 3 for the DBO subtask, and rank 4 for both the VIO and DEF subtasks.
The \texttt{ModernGBERT-1B} ensemble in submission 2 and the calibrated blend of models in submission 3 achieved identical best scores for C2A, DBO, and VIO, while the homogeneous \texttt{GBERT-large} ensemble in submission 4 achieved our best DEF score.
At the same time, the identical VIO score observed across different ensemble configurations suggests that simply increasing ensemble size or combining model families may not be sufficient for this subtask.
This may be due to the fine-grained label structure, class imbalance, or insufficient diversity among the submitted models.
Future work may benefit from an in-depth error analysis and from developing feature representations for long-tailed categories, rather than relying only on larger ensembles.

%% file: sections/limitations.tex
\section*{Limitations}

Our systems were developed for the GermEval 2026 shared task data and should not be assumed to generalize without further evaluation to other platforms, time periods, or forms of harmful content. 
Although we did not use GermEval 2025 VIO data or model checkpoints, the overlap between the GermEval 2025 training set and the GermEval 2026 test set should be considered when interpreting results from systems that use resources derived from the earlier task.
Because harmful content detection can affect moderation decisions and political communication research, we view these models as tools for supporting human analysis rather than as stand-alone systems for enforcement or decision making.